%% file: main.tex
\documentclass[10pt,twocolumn,letterpaper]{article}
\usepackage{omnistage}
\def\withsupplement{1}
\input{preamble}
\input{authors}

\title{\papertitle}
\date{}

\begin{document}
\twocolumn[{%
  \maketitle
  \input{figures/teaser}
  \par
}]

\internshipnote
\input{src/0_abstract}
\clearpage
\input{src/1_intro}
\input{src/2_related_work}

\input{src/3_method}

\input{src/4_experiments}

\begingroup
\widowpenalty=10000
\input{src/5_conclusion}
\par\endgroup
\clearpage
\input{src/6_references}
\input{src/X_suppl}

\end{document}

%% file: preamble.tex
\graphicspath{{figures/}}
\usepackage{colortbl}

\newcommand{\methodname}{OmniStage\xspace}
\newcommand{\datasetname}{OmniVid\xspace}
\newcommand{\evalsetname}{OmniVid-Eval\xspace}
\newcommand{\papertitle}{OmniStage: Directable Video Generation by Routing Unaligned Appearance References to Coarse 3D Geometry}
\definecolor{rankfirst}{HTML}{81C995}
\definecolor{ranksecond}{HTML}{B6DFBF}
\definecolor{rankthird}{HTML}{E3F2E6}

\definecolor{linkblue}{rgb}{0.21,0.49,0.74}
\usepackage[pagebackref,breaklinks,colorlinks,allcolors=linkblue]{hyperref}

\newcommand{\suppref}[2]{%
  \ifdefined\withsupplement
    \hyperref[#1]{Appendix~\ref*{#1}}%
  \else
    Appendix~#2%
  \fi
}

%% file: authors.tex
\author{%
  Jiayi Wu\textsuperscript{1,2}\qquad
  Zhimin Chen\textsuperscript{2}\qquad
  Rui Zhao\textsuperscript{2}\qquad
  Florian Schiffers\textsuperscript{2}\\[0.2em]
  Xinjie Li\textsuperscript{2}\qquad
  Zhenyu Liao\textsuperscript{2}\qquad
  Yezhou Yang\textsuperscript{2}\qquad
  Vimal Bhat\textsuperscript{2}\\[0.3em]
  \normalsize\textsuperscript{1}University of Maryland, College Park
  \qquad\textsuperscript{2}Amazon\\[0.3em]
  \normalsize Project page: \url{https://jiayi-wu-leo.github.io/omnistage/}
}
\newcommand{\internshipnote}{%
  \begingroup
  \renewcommand{\thefootnote}{}%
  \footnotetext[0]{This work was done during Jiayi Wu's internship at Amazon.}%
  \endgroup
}
\hypersetup{%
  pdftitle={OmniStage: Directable Video Generation by Routing Unaligned Appearance References to Coarse 3D Geometry},
  pdfauthor={Jiayi Wu, Zhimin Chen, Rui Zhao, Florian Schiffers, Xinjie Li, Zhenyu Liao, Yezhou Yang, Vimal Bhat},
  pdfsubject={},
  pdfkeywords={}
}

%% file: figures/teaser.tex
\vspace{-24pt}
\begin{minipage}{\textwidth}
  \centering
  \includegraphics[trim=0bp 11bp 0bp 11bp,clip,width=\linewidth]{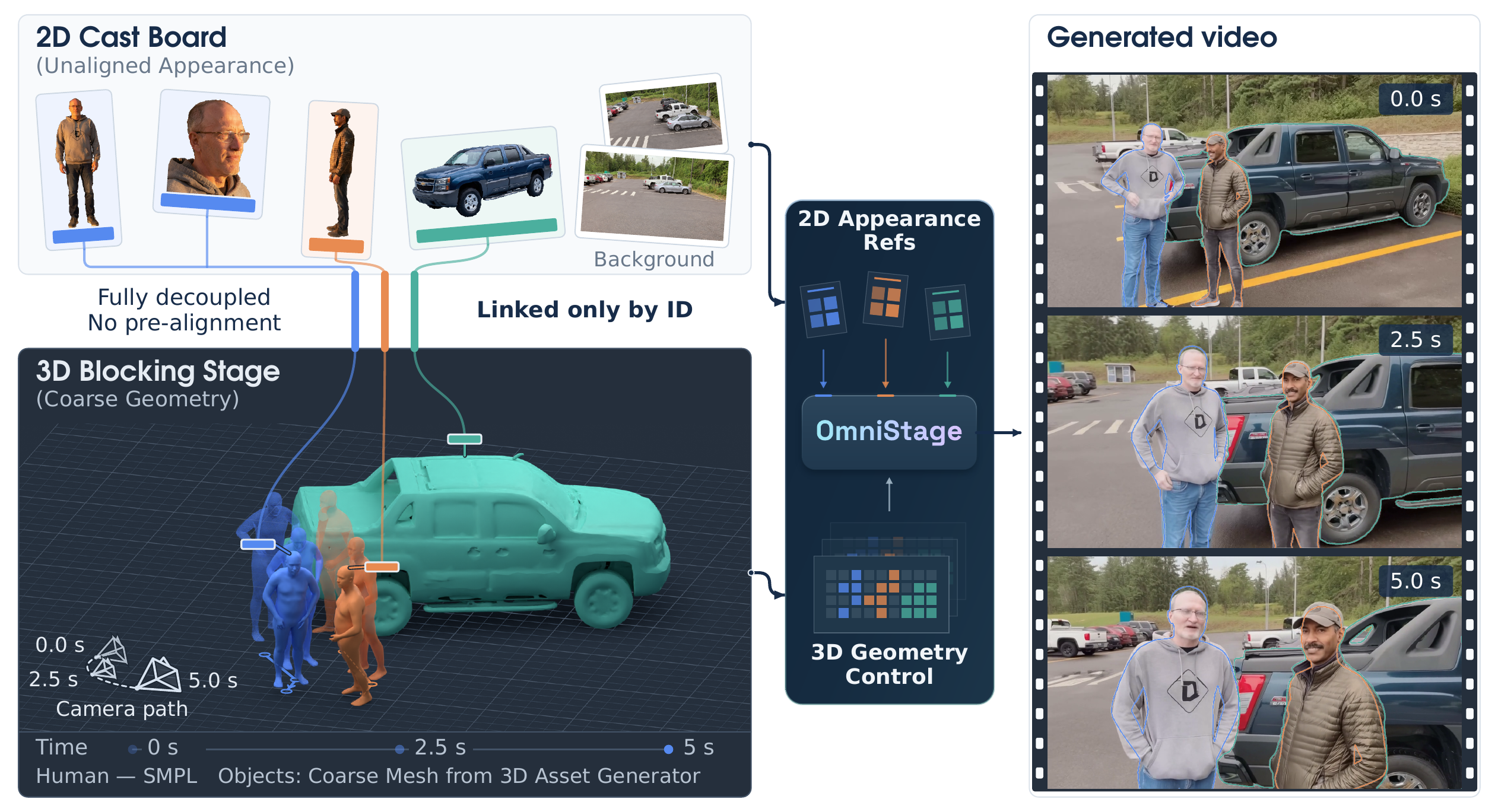}
  \captionsetup{hypcap=false,skip=6pt}
  \captionof{figure}{\textbf{Cast in 2D, direct in 3D.}
  \methodname combines geometric controls rendered from editable coarse 3D scenes with independently supplied, unaligned appearance references for each foreground subject and the background.
  By linking each foreground appearance reference to its corresponding coarse 3D asset through instance IDs, it synthesizes videos under precise scene and camera control while retaining unaligned source references throughout denoising, without intermediate keyframe alignment.
  The figure illustrates this workflow with SMPL~\cite{smpl2015} humans and generated object meshes, showing earlier poses faded in shared coordinates.
  The three generated frames at right include timestamps and colored contours from the geometric controls as illustrative overlays that do not appear in the raw videos.}
  \label{fig:teaser}
\end{minipage}
\par\vspace{2pt}

%% file: src/0_abstract.tex
\begin{abstract}
Directable video generation requires models to natively incorporate independently supplied, unaligned appearance references for each foreground subject and the background while supporting precise scene and camera control.
Existing multistage workflows pre-align references through intermediate keyframes, restricting this flexibility and risking information loss, inconsistencies between keyframes, and cascading errors.
We introduce \methodname, based on the idea that instance identity links frame-level geometric controls with persistent global appearance references. A single video diffusion model jointly learns appearance routing and video synthesis under 3D scene and camera control.
Foreground appearance references are routed to designated instances in the geometric controls, while background references supply global context. All remain directly accessible throughout denoising.
Since such paired training data are not naturally available, we develop an automated pipeline to derive geometric controls, instance correspondences, appearance references, and text from ordinary videos, providing supervision for this joint learning at scale.
Reference augmentation simulates misalignment encountered during authoring, while the original videos remain as targets, requiring neither ground-truth 3D annotations nor synthetic target videos.
Users can thus arrange and animate coarse 3D human and object models, specify camera trajectories, and independently assign appearance references.
Experiments demonstrate performance competitive with or superior to state-of-the-art baselines across camera, human-motion, and object control, with high visual quality.
\looseness=-1\par
\end{abstract}

%% file: src/1_intro.tex
\section{Introduction}
\label{sec:intro}

Modern video generation models already produce videos of high visual quality~\cite{wan2025}.
Yet visual quality alone is insufficient for directing a video to express a precise creative intent.
Creators must decide how the scene is arranged, how subjects and the camera move, and what each element looks like.
Traditional 3D production offers extensive control over these decisions, but building detailed assets and configuring materials, animation, lighting, and rendering require substantial production effort~\cite{videofrom3d2025}.
This motivates an alternative: retain explicit, interactive control over coarse 3D scenes that are inexpensive to construct and edit, and repurpose pretrained video models to synthesize visual details from specified appearance references.

Recent work has extensively explored control over individual elements in video generation, introducing specialized models for camera motion, human motion, and object trajectories~\cite{motionctrl2023,cameractrl2024,motioncanvas2025,dreamvideoomni2026}.
Many of these models retain a frame-to-video formulation: they extend an initial frame or interpolate between endpoints or keyframes under additional motion or structural constraints~\cite{motioncanvas2025,videofrom3d2025}.
In reference-driven 3D creation, such models are often incorporated into a reference-to-keyframe-to-video workflow, where a preceding image model handles keyframe synthesis and, crucially, the alignment of source appearances with the target geometric controls~\cite{videofrom3d2025}.
The video model then primarily serves as a generative inbetweener.
Using keyframes as intermediate outputs complicates the workflow, constrains creative flexibility, and introduces risks of information loss and cascading errors that make temporal consistency and sustained reference fidelity difficult to enforce.
This reflects a compromise between model interfaces, inserting an alignment step between creative intent and video generation.

To address the information loss and limitations on creative flexibility introduced by pre-aligning appearance through intermediate keyframes, we introduce \methodname, which enables flexible use of unaligned appearance references while maintaining precise 3D control over camera trajectories, scene layout, and object motion (\cref{fig:teaser}).
At inference, a user-specified coarse 3D scene is rendered into geometric controls with explicit instance IDs: masked surface-normal sequences and corresponding ID maps.
The video model takes these controls, appearance references, and text, retaining source references throughout denoising.
Through explicit instance correspondence, it jointly learns to route foreground appearance references to their designated instances and synthesize video within a single video diffusion process.

To train this framework at scale, we use pretrained foundation models to automatically estimate surface normals, track instances, construct appearance references, and extract text descriptions from ordinary videos (\cref{fig:data_pipeline}).
To discourage the model from learning copy-and-paste shortcuts and simulate the misalignment between appearance references and geometric controls encountered in practical authoring, we augment references across poses, viewpoints, and contexts while retaining instance correspondence.
The original videos remain as the training targets.
The data construction pipeline requires neither ground-truth 3D annotations nor synthetic target videos.

Using the constructed training data, we train the video diffusion model to jointly learn appearance routing and video synthesis from geometric controls, unaligned appearance references, and text (\cref{fig:method}).
Geometric control sequences describe the target scene frame by frame, while foreground appearance references are arranged in randomized layouts on a separate 2D canvas without being assigned to target video timestamps.
This setting decouples appearance conditioning from geometric control in space and time.
We assign matching instance IDs to each foreground appearance reference and its corresponding scene instance in the geometric controls.
These ID cues let the video model learn foreground appearance routing through joint attention, while background references provide global appearance context.
At inference, creators arrange and animate coarse 3D assets, specify a camera trajectory, select appearance references for each instance and the background, and add details through text.
\methodname synthesizes video directly from the rendered controls, references, and text.

Our contributions are twofold:
\begin{itemize}
  \item We present \methodname, a single-stage framework for directable video generation that combines decoupled conditioning with explicit instance correspondence to route unaligned foreground appearance references to their designated scene instances within a video diffusion model.
  \item We develop an automated, scalable pipeline to construct \datasetname, a dataset pairing ordinary videos with geometric controls, instance correspondences, unaligned appearance references, and text for learning joint appearance routing and video synthesis, without requiring ground-truth 3D annotations or synthetic target videos.
\end{itemize}

%% file: src/2_related_work.tex
\section{Related Work}
\label{sec:related_work}

\input{src/related_work/camera_scene_control}
\input{src/related_work/reference_generation}

%% file: src/related_work/camera_scene_control.tex
\subsection{Camera and Scene Control}

Recent methods explore camera control through learned camera embeddings, as in ReCamMaster~\cite{recammaster2025}, and explicit geometric guidance from point clouds or 3D tracks, as in TrajectoryCrafter~\cite{trajectorycrafter2025}, Vista4D~\cite{vista4d2026}, WorldForge~\cite{worldforge2026}, and Diffusion as Shader~\cite{diffusionasshader2025}.
SCAIL~\cite{scail2026}, MultiAnimate~\cite{multianimate2026}, and One-to-All Animation~\cite{onetoall2026} provide pose-driven character control in the 2D image plane.
Uni3C~\cite{uni3c2025}, VerseCrafter~\cite{versecrafter2026}, and SymphoMotion~\cite{symphomotion2026} combine 3D camera control with human or object motion.
However, many geometry-guided video pipelines assume that appearance is already aligned with the controls at anchor frames, or delegate the synthesis of such aligned frames to a preceding image generation or editing model~\cite{diffusionasshader2025,videofrom3d2025}.
Passing appearance only through these anchors complicates the workflow, risks losing source details, and leaves video synthesis without direct, sustained conditioning on the original unaligned references.
\methodname retains the original unaligned foreground and background references as persistent context throughout video denoising and learns to flexibly route foreground appearances to designated 3D scene instances within a single video diffusion pipeline.

%% file: src/related_work/reference_generation.tex
\subsection{Reference-Conditioned Video Generation and Editing}

Reference-conditioned video models commonly incorporate reference images as global appearance context, with text prompts describing subjects and coarse spatial relationships.
Phantom~\cite{phantom2025} follows this formulation for generation, while VACE~\cite{vace2025} and UniVideo~\cite{univideo2025} extend reference conditioning to general generation and editing with video inputs.
NSP~\cite{Li_2026_CVPR} uses an existing video and a text description as conditions to generate a video depicting a plausible future scene.
Although these models can combine multiple conditions, their general interfaces lack an explicit mechanism for routing unaligned appearance references to designated scene instances under precise camera and scene control.
\methodname uses unaligned foreground object instance and background appearance references as persistent global context.
Rendering coarse 3D models of foreground humans and objects with specified layouts, motions, and camera trajectories produces masked surface-normal sequences and corresponding instance-ID maps for geometric control.
The model uses shared instance IDs to route foreground appearance references to their designated scene instances and synthesize videos aligned with the creator's intent.

%% file: src/3_method.tex
\section{Method}
\label{sec:method}

\methodname separates frame-level geometric controls from persistent appearance references and connects them through foreground-instance assignments.
We adapt a pretrained video diffusion model to jointly learn appearance routing and video synthesis, supervised by ordinary videos and automatically constructed conditions.
At inference, editable 3D scenes supply rendered controls, while independently selected references remain available throughout denoising.

\input{src/method/task}
\input{src/method/data_construction}

\input{src/method/learning}

\input{src/method/generation}

%% file: src/method/task.tex
\subsection{Problem Formulation}
\label{sec:task}

Let $\mathcal S$ specify coarse 3D human and object assets, their per-frame poses and placement, and a camera trajectory with intrinsics.
A foreground instance is one human or object whose identity persists within the clip, indexed by $k\in\{1,\ldots,K\}$.
Appearance inputs comprise foreground reference images $\mathcal R=\{r_j\}_{j=1}^{J}$, their assignments $\mathbf a=(a_j)_{j=1}^{J}$ with $a_j\in\{1,\ldots,K\}$, and background references $\mathcal B$.
Several references may be assigned to the same instance.
Optional text $c$ supplies additional visual details.
We seek a conditional model for video generation parameterized by $\theta$:
\begin{equation}
  p_\theta(X\mid\mathcal S,\mathcal R,\mathbf a,\mathcal B,c),
  \label{eq:task}
\end{equation}
where $X=\{x_t\}_{t=1}^{T}$ should follow the specified layout, motion, and camera trajectory while preserving the assigned appearances in a coherent video.
References need not match the specified poses, viewpoints, spatial layout, or video timestamps.
Each foreground reference must still be assigned to a specific scene instance.

%% file: src/method/data_construction.tex
\subsection{Control Representation and Training Data}
\label{sec:data}

\input{figures/data_pipeline}
Learning from ordinary videos while supporting editable 3D scenes requires a common representation that can be estimated from monocular video and rendered from coarse assets, without requiring complete 3D reconstruction of the training videos.
We use geometric controls with explicit instance IDs: a masked surface-normal sequence $N$ and a corresponding sequence $I$ of discrete instance-ID maps.
Each pixel in $I$ stores its foreground instance ID $k$, or zero for background or unassigned regions.

Training controls encode the orientations of visible surfaces on a 2D image grid.
At inference, rendering resolves visibility through depth ordering and records the corresponding normals in the same view-space convention, providing a consistent representation.
Normal directions are independent of absolute scene scale and can be efficiently obtained from standard 3D renderers.
Pixel locations and masks encode projected layout and silhouettes. Temporal changes reflect object and camera motion.
Video-derived controls follow observed silhouettes, whereas coarse assets provide approximate ones.
We sample spatial perturbations independently for non-person instances during training to accommodate this silhouette mismatch.

Our automated pipeline (\cref{fig:data_pipeline}) constructs \datasetname through two conditioning branches, using ordinary videos $X$ as unchanged training targets without ground-truth 3D annotations or synthetic target videos.

\input{src/data/geometry}
\input{src/data/references}

%% file: figures/data_pipeline.tex
\begin{figure*}[t]
  \centering
  \captionsetup{skip=4pt}
  \includegraphics[width=0.99\textwidth]{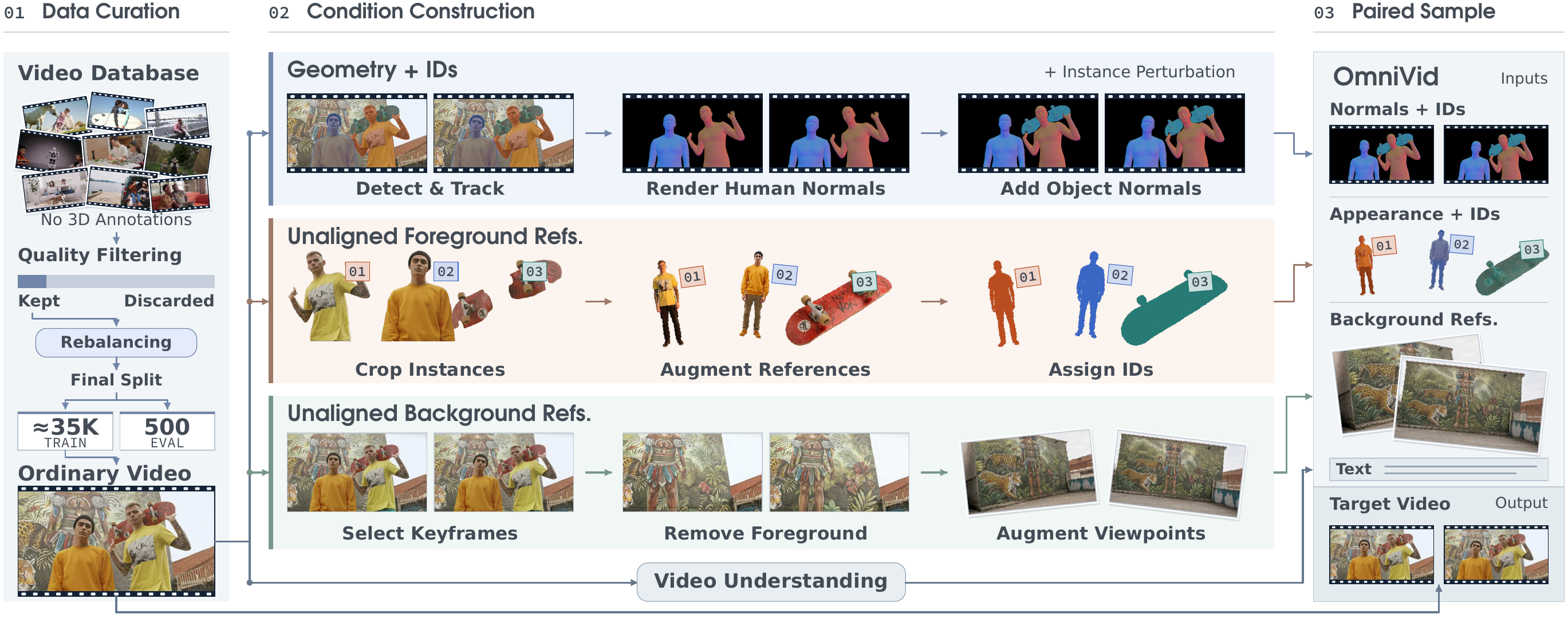}
  \caption{\textbf{Automated construction of training data.}
  From ordinary videos, specialized pretrained models detect and track instances (Claude Opus 4.6, SAM3.1), providing masks and IDs to assemble geometric controls from human normals rendered from SAM~3D Body meshes and NormalCrafter object normals.
  In parallel, FLUX.2~\cite{flux22025} augments tracked crops and SAM3 masks them, forming foreground references with matching IDs.
  For background references, HunyuanImage-3.0-Instruct~\cite{hunyuanimage3instruct2026} removes foregrounds from selected keyframes before FLUX.2 augments viewpoints.
  Reference augmentation and independent per-instance spatial perturbations simulate authoring misalignment while preserving instance correspondence.
  Claude Opus 4.6 adds text, completing each training pair with the unchanged original video.}
  \label{fig:data_pipeline}
\end{figure*}

%% file: src/data/geometry.tex
\paragraph{Geometric controls.}
\label{sec:data_geometry}

The vision--language model Claude Opus 4.6 identifies foreground instances, and SAM3.1~\cite{sam32025} segments and tracks them.
Human normals are rendered from meshes predicted by SAM~3D Body~\cite{sam3dbody2026}, while NormalCrafter~\cite{normalcrafter2025} estimates normals for other foreground objects.
Tracked masks assemble $N$ and $I$ aligned with $X$; persistent IDs supply the reference-to-instance assignments $\mathbf a$.
Quality screening filters out invalid control bundles.

For each non-person instance, we independently sample an image-space transform and apply it consistently across frames to copies of its normal and instance-ID maps, while keeping $X$ unchanged (\suppref{sec:supp_implementation}{A}).

%% file: src/data/references.tex
\paragraph{Appearance references.}
\label{sec:data_references}

Tracked crops form instance-specific banks for sampling foreground references $\mathcal R$, with low-quality or heavily occluded views excluded.
To discourage copy-paste learning and simulate misalignment during authoring, reference editing varies pose, viewpoint, or illumination while aiming to preserve subject identity~\cite{phantomdata2025}.
Background references $\mathcal B$ use one to three keyframes selected by camera-motion magnitude. Image editing removes foreground content and augments viewpoints to yield unaligned global references.
Claude Opus 4.6 generates structured captions $c$ to supplement the visual inputs, while reference-to-instance assignments are retained (\suppref{sec:supp_data}{B}).

%% file: src/method/learning.tex
\subsection{Learning Appearance Routing and Video Synthesis}
\label{sec:learning}
\label{sec:routing}

\input{figures/method}

\paragraph{Learning objective.}
From the training tuples $(N,I,\mathcal R,\mathbf a,\mathcal B,c)$ constructed in \cref{sec:data}, we form conditions $\mathcal C$ that encode reference-to-instance assignments through matching ID codes.
We jointly learn appearance routing and video synthesis under a single flow-matching objective, using the original video $X$ as the target.
We adapt the Wan2.2-14B backbone~\cite{wan2025,videoxfun2025} using low-rank adaptation (LoRA)~\cite{lora2021} and selected conditioning parameters (\cref{fig:method}).
The variational autoencoder (VAE), text encoder, base transformer weights, and existing noisy-video projection channels remain frozen.
Both noise experts share the conditioning interface.
Let $E$ be the frozen VAE encoder, $z_0=E(X)$, and $\epsilon$ be standard Gaussian noise.
At noise level $\sigma\in[0,1]$, $z_\sigma=(1-\sigma)z_0+\sigma\epsilon$.
We train the velocity predictor with flow matching~\cite{flowmatching2022}:
\begin{equation}
  \mathcal L_{\mathrm{FM}}
  =\mathbb E\!\left[
    \left\|v_\theta(z_\sigma,\sigma,\mathcal C)
                 -(\epsilon-z_0)\right\|_2^2
  \right].
  \label{eq:loss}
\end{equation}
Optimization and conditioning dropout are detailed in \suppref{sec:supp_implementation}{A}.

\input{src/method/decoupled_conditions}
\input{src/method/routing}

%% file: figures/method.tex
\begin{figure*}[t]
  \centering
  \captionsetup{skip=4pt}
  \includegraphics[width=0.99\textwidth]{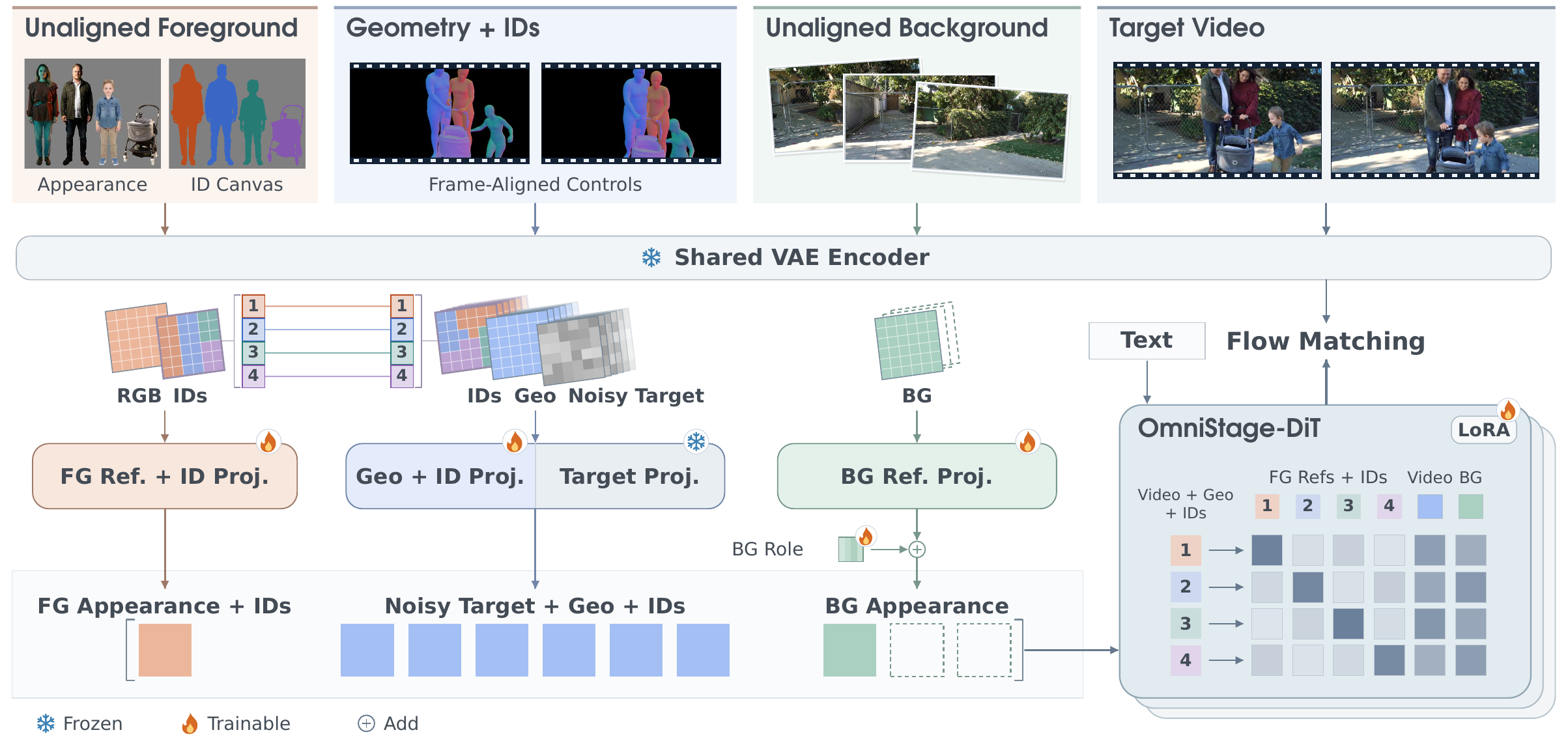}
  \caption{\textbf{Architecture and training of \methodname.}
  A shared frozen VAE separately encodes masked surface normals, foreground appearance, their corresponding ID codes, background references, and the target video.
  Matching IDs link foreground appearance references to geometric controls, and the projected latents form a joint token sequence processed by OmniStage-DiT with text conditioning.
  Joint attention uses these ID cues to learn soft associations between foreground appearance references and their designated instances in the geometric controls, while integrating global background context.
  Flow matching trains the model to transfer designated appearances and synthesize video from noisy target latents.
  At inference, generation starts from Gaussian video noise, with all conditions retained throughout denoising.
  Geo denotes normal latents.
  Latents, tokens, and attention weights are schematic.}
  \label{fig:method}
\end{figure*}

%% file: src/method/decoupled_conditions.tex
\paragraph{Decoupled references and instance IDs.}
\label{sec:decoupled}

To construct $\mathcal C$, we arrange foreground appearance references on a separate 2D canvas whose positions and tiles do not specify output positions or timestamps.
To retain instance correspondence, we label each reference's foreground mask and the regions of its assigned instance in $I$ with the same ID code.
This gives reference-side ID-code maps and the video-side ID-code sequence $C^V$.
We pack the references and their ID-code maps with the same layout into an appearance canvas $A$ and an ID-code canvas $C^R$.
The spatial perturbations in \cref{sec:data} are applied jointly to $N$ and $C^V$, giving training inputs $\widetilde N,\widetilde C^V$.
At inference, these equal $N,C^V$.
Packing and code-encoding details are provided in \suppref{sec:supp_implementation}{A}.

%% file: src/method/routing.tex
\paragraph{Joint tokenization.}
We encode the prepared canvases and geometric controls with $E$, then map channel-concatenated latents to video and foreground-reference tokens with separate input projections $P_V$ and $P_R$, respectively (\cref{fig:method}):
\begin{equation}
\begin{aligned}
  H_V &= P_V\!\left([z_\sigma;E(\widetilde N);E(\widetilde C^V)]\right),\\
  H_R &= P_R\!\left([E(A);E(C^R)]\right).
\end{aligned}
\label{eq:tokens}
\end{equation}
Matching ID codes accompany normal controls and reference appearance.
Each background reference is independently VAE-encoded and projected, with a learned background role embedding added to form global context tokens $H_B$ without foreground instance IDs.
The transformer processes the joint sequence $H=[H_R;H_V;H_B]$ together with text conditioning.

\paragraph{ID-guided appearance routing.}
Within $H$, matching ID codes provide a common instance cue for foreground-reference and video tokens.
The model learns soft reference-to-video associations through joint self-attention, using these cues to relate appearance references to the corresponding geometric controls.
Flow-matching supervision trains the model to transfer designated appearances under the specified poses, layout, and motion while drawing on video and background context.
Implementation details are provided in \suppref{sec:supp_implementation}{A}.

\input{figures/table_main}

\paragraph{Reference encoding and rotary positions.}
We assign rotary position embeddings (RoPE)~\cite{roformer2021} to $H$ to preserve video--control alignment without assigning reference images to output timestamps (\cref{fig:rope}).
Instance-specific foreground transfer and global background context motivate different encoding paths and temporal assignments.
Foreground appearance and ID latents reuse the backbone's reference-frame position $0$.
Video, normal, and ID latents share positions $1,\ldots,T_z$, where $T_z$ is the latent video length. Independently encoded background references occupy distinct negative positions.
The backbone's spatial RoPE is retained within each input grid.
Encoding and positional details are provided in \suppref{sec:supp_implementation}{A}.

\input{figures/rope}

%% file: figures/table_main.tex
\begin{table*}[t]
  \centering
  \captionsetup{skip=4pt}
  \caption{\textbf{Camera control, pose following, and visual quality on the 500-clip \evalsetname benchmark.}
  The complete test set contains 200 single-person and 300 multi-person clips.
  Dashes indicate unsupported settings. $^\dagger$ marks quality scores on the 200 single-person clips only, excluded from the full-set ranking.
  Both quality scores are scaled by 100. Green shades mark the top three results per column (darkest first), ranked before rounding.}
  \label{tab:main}
  \footnotesize
  \setlength{\tabcolsep}{2.2pt}
  \renewcommand{\arraystretch}{1.25}
  \begin{tabular*}{\textwidth}{@{\extracolsep{\fill}}l*{11}{c}}
    \toprule
    Method & \multicolumn{3}{c}{Camera (500)} & \multicolumn{3}{c}{Single-person pose (200)} & \multicolumn{3}{c}{Multi-person pose (300)} & \multicolumn{2}{c}{Visual quality (500)} \\
    \cmidrule(lr){2-4} \cmidrule(lr){5-7} \cmidrule(lr){8-10} \cmidrule(lr){11-12}
    & \shortstack{RotErr\\($^\circ$) $\downarrow$}
    & \shortstack{TransErr\\(m) $\downarrow$}
    & \shortstack{RPE$_{\mathrm{rot}}$\\($^\circ$) $\downarrow$}
    & \shortstack{PCK\\@0.05 $\uparrow$}
    & \shortstack{PA-MPJPE\\(mm) $\downarrow$}
    & \shortstack{Det.\\$\uparrow$}
    & \shortstack{PCK\\@0.05 $\uparrow$}
    & \shortstack{PA-MPJPE\\(mm) $\downarrow$}
    & \shortstack{Det.\\$\uparrow$}
    & \shortstack{VBench\\Quality $\uparrow$}
    & \shortstack{VBench-2.0\\Human $\uparrow$} \\
    \midrule
Uni3C & 1.96 & \cellcolor{rankthird} 0.178 & \cellcolor{ranksecond} 0.120 & 0.316 & 72.6 & 0.890 & 0.315 & 86.3 & 0.808 & 82.09 & 90.56 \\
ReCamMaster & 3.48 & 0.230 & 0.208 & 0.653 & \cellcolor{rankfirst} \textbf{28.1} & 0.941 & 0.540 & \cellcolor{rankfirst} \textbf{37.8} & 0.874 & 82.44 & \cellcolor{rankthird} 92.28 \\
Vista4D & \cellcolor{rankfirst} \textbf{1.50} & 0.213 & \cellcolor{rankthird} 0.122 & 0.587 & 71.6 & 0.985 & 0.584 & 66.1 & 0.922 & \cellcolor{rankthird} 82.77 & \cellcolor{ranksecond} 93.05 \\
WorldForge & 2.44 & 0.259 & 0.198 & 0.591 & 82.9 & 0.983 & 0.605 & 72.9 & 0.897 & 81.38 & 89.83 \\
TrajectoryCrafter & \cellcolor{rankthird} 1.63 & \cellcolor{ranksecond} 0.176 & 0.133 & 0.499 & 79.7 & 0.989 & 0.468 & 71.9 & 0.914 & 79.86 & 88.65 \\
VACE & 2.09 & 0.230 & 0.137 & \cellcolor{ranksecond} 0.919 & \cellcolor{rankthird} 37.0 & \cellcolor{rankthird} 0.994 & \cellcolor{rankfirst} \textbf{0.850} & \cellcolor{rankthird} 43.4 & \cellcolor{rankfirst} \textbf{0.967} & 80.32 & 89.69 \\
SCAIL & -- & -- & -- & 0.663 & 59.3 & 0.954 & 0.489 & 72.6 & 0.859 & \cellcolor{ranksecond} 82.78 & 90.71 \\
MultiAnimate & -- & -- & -- & 0.813 & 55.0 & 0.967 & \cellcolor{rankthird} 0.694 & 66.4 & \cellcolor{rankthird} 0.923 & 82.60 & 87.71 \\
One-to-All & -- & -- & -- & 0.858 & 52.0 & \cellcolor{ranksecond} 0.996 & -- & -- & -- & \textcolor{black!50}{83.30$^\dagger$} & \textcolor{black!50}{89.95$^\dagger$} \\
Wan-Animate & -- & -- & -- & \cellcolor{rankthird} 0.872 & 52.3 & 0.983 & -- & -- & -- & \textcolor{black!50}{82.11$^\dagger$} & \textcolor{black!50}{90.68$^\dagger$} \\
\midrule
\textbf{Ours} & \cellcolor{ranksecond} 1.58 & \cellcolor{rankfirst} \textbf{0.175} & \cellcolor{rankfirst} \textbf{0.101} & \cellcolor{rankfirst} \textbf{0.919} & \cellcolor{ranksecond} 32.6 & \cellcolor{rankfirst} \textbf{0.997} & \cellcolor{ranksecond} 0.850 & \cellcolor{ranksecond} 37.9 & \cellcolor{ranksecond} 0.967 & \cellcolor{rankfirst} \textbf{82.79} & \cellcolor{rankfirst} \textbf{93.26} \\
    \bottomrule
  \end{tabular*}
\end{table*}

%% file: figures/rope.tex
\begin{figure}[t]
  \centering
  \captionsetup{skip=4pt}
  \includegraphics[width=\linewidth]{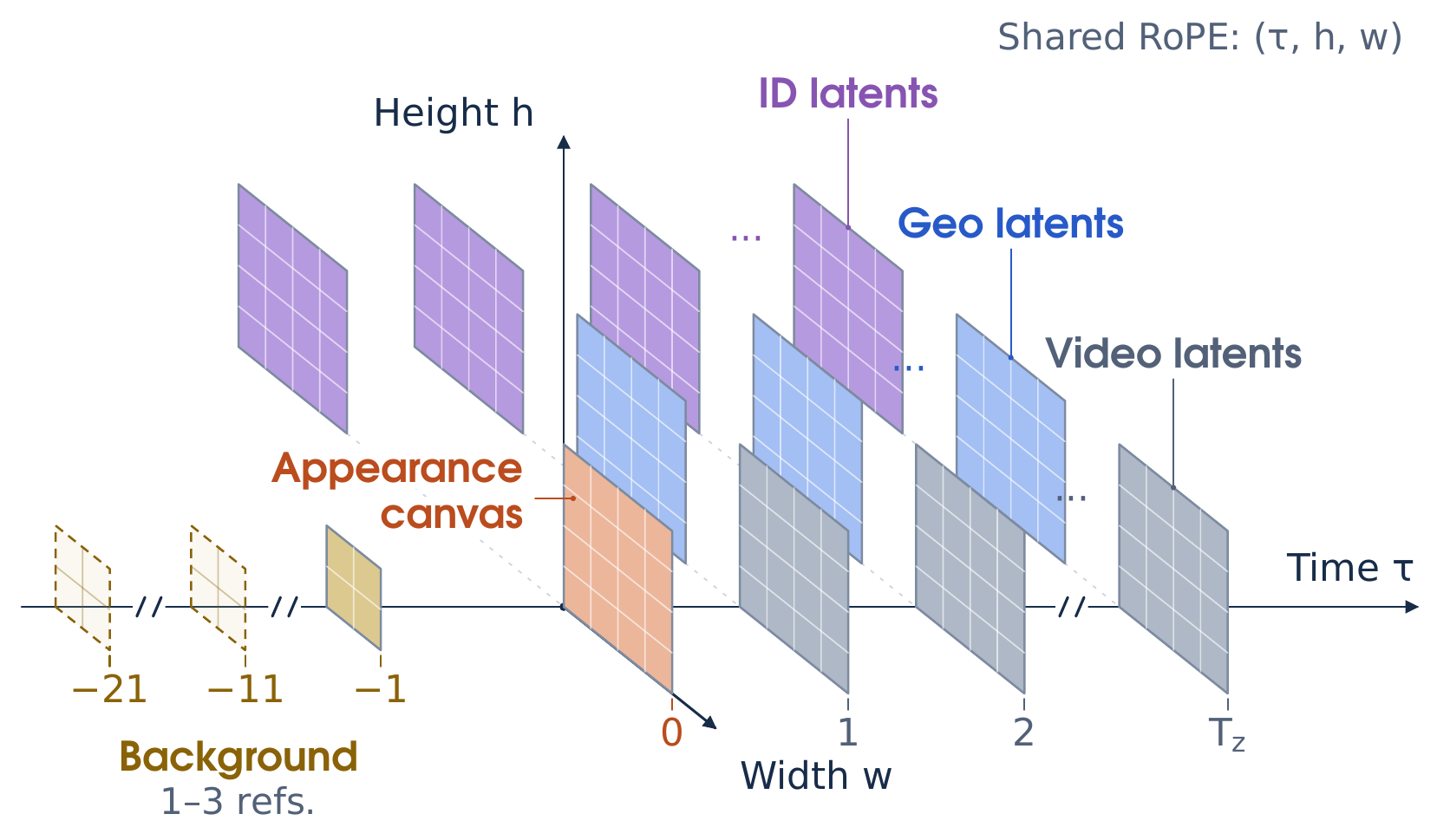}
  \caption{\textbf{Three-dimensional RoPE arrangement.}
  Foreground appearance and ID latents occupy $\tau=0$; video, normal (Geo), and ID latents share $\tau=1,\ldots,T_z$.
  Independent background references occupy $\tau=-1,-11,-21$; dashed planes denote optional views.
  Each input retains local spatial coordinates $(h,w)$.
  Aligned latent channels share $(\tau,h,w)$ after joint patchification; their depth separation is for visualization only.
  Grids and sampled frames are schematic, and axis breaks compress temporal gaps.}
  \label{fig:rope}
\end{figure}

%% file: src/method/generation.tex
\subsection{Inference with Editable 3D Scenes}
\label{sec:inference}

As illustrated in \cref{fig:teaser}, creators specify $\mathcal S$ by arranging and animating coarse 3D human and object assets and setting a camera trajectory.
Rendering $\mathcal S$ produces $N$ and $I$ in the same view-space normal convention used for training.
Reference foreground masks and assignments $\mathbf a$ form the appearance and ID canvases from $\mathcal R$, while background references $\mathcal B$ and text $c$ supply additional context.
Changing $a_j$ reassigns reference $r_j$ to another scene instance.
Starting from Gaussian video noise, the learned model generates a video with these conditions retained throughout denoising.
Only video tokens are decoded; reference tokens provide conditioning rather than output frames.
No target video or control-aligned intermediate keyframe is required.

%% file: src/4_experiments.tex
\newpage
\section{Experiments}
\label{sec:experiments}

\input{src/experiments/setup}
\input{src/experiments/comparisons}

\input{src/experiments/user_study}

\input{src/experiments/ablations}

%% file: src/experiments/setup.tex
\subsection{Experimental Setup}
\label{sec:exp_setup}

\paragraph{Implementation.}
\methodname builds on Wan2.2-Fun-A14B-Control and generates 81-frame videos at $720\times1280$ resolution and 16\,fps.
We optimize rank-64 LoRA adapters and conditioning parameters with AdamW~\cite{adamw2019}, using base learning rates of $10^{-4}$ and $10^{-5}$, respectively.
The VAE and text encoder remain frozen.
Further implementation details are provided in \suppref{sec:supp_implementation}{A}.

\paragraph{Evaluation.}
We evaluate camera and human-motion control on \evalsetname and object control on HUMOTO~\cite{humoto2025}.
We assess camera control through rotation error (RotErr), translation error (TransErr), and rotational relative pose error (RPE$_{\mathrm{rot}}$).
Human-motion control is measured by the percentage of correct keypoints (PCK), Procrustes-aligned mean per-joint position error (PA-MPJPE), and detection rate (Det.).
Object control is measured by object motion error (ObjMC), mean intersection over union (mIoU) of masks, and track rate.
We quantify visual quality and human fidelity with VBench~\cite{vbench2023} Quality and VBench-2.0~\cite{vbench22025} Human Fidelity, respectively.
A blinded user study assesses preferences for naturalness and overall visual quality.
Each baseline uses its supported conditioning interface and implementation-specific output resolution.
Metric definitions, valid-observation handling, and comparison settings are detailed in \suppref{sec:supp_eval}{C}.

%% file: src/experiments/comparisons.tex
\input{src/experiments/camera_human_control}
\input{src/experiments/object_control}

%% file: src/experiments/camera_human_control.tex
\subsection{Camera and Human-Motion Control}
\label{sec:camera_human_control}
\label{sec:camera_control}
\label{sec:human_motion_control}

\input{figures/qualitative}

\paragraph{Protocol.}
We compare \methodname with representative methods for camera control, human-motion control, and joint control of both on the complete \evalsetname test set.
It contains 500 clips with camera and human-motion control signals: 200 single-person and 300 multi-person clips.
We report RotErr, TransErr, and RPE$_{\mathrm{rot}}$ only for methods accepting camera control.
We compare ViPE-estimated~\cite{vipe2025} source and generated camera trajectories relative to their first frame after least-squares translation-scale alignment.
RPE$_{\mathrm{rot}}$ uses consecutive evaluated frames.
PCK@0.05 thresholds keypoint error at 5\% of the image-clipped target-keypoint box's longer side.
PCK and PA-MPJPE average over matched person-frames.
Detection rate divides matched by target person-frames.
Because One-to-All and Wan-Animate~\cite{wananimate2025} do not support multi-person control, we evaluate them only on the 200 single-person clips and exclude their quality scores from the full-set ranking.

\paragraph{Results.}
As shown in \cref{tab:main}, \methodname jointly controls camera trajectories and human motion with performance competitive with state-of-the-art baselines in both tasks, surpassing them on several metrics while maintaining high visual quality.
\Cref{fig:qualitative} shows that \methodname produces stable, coherent results in challenging scenes involving complex or fast human motion and human--object interactions.
Most baselines exhibit artifacts in these examples, including extra limbs, incorrect interactions, and foreground--background inconsistencies.

%% file: figures/qualitative.tex
\begin{figure*}[t]
  \centering
  \captionsetup{skip=4pt}
  \includegraphics[width=0.93\textwidth]{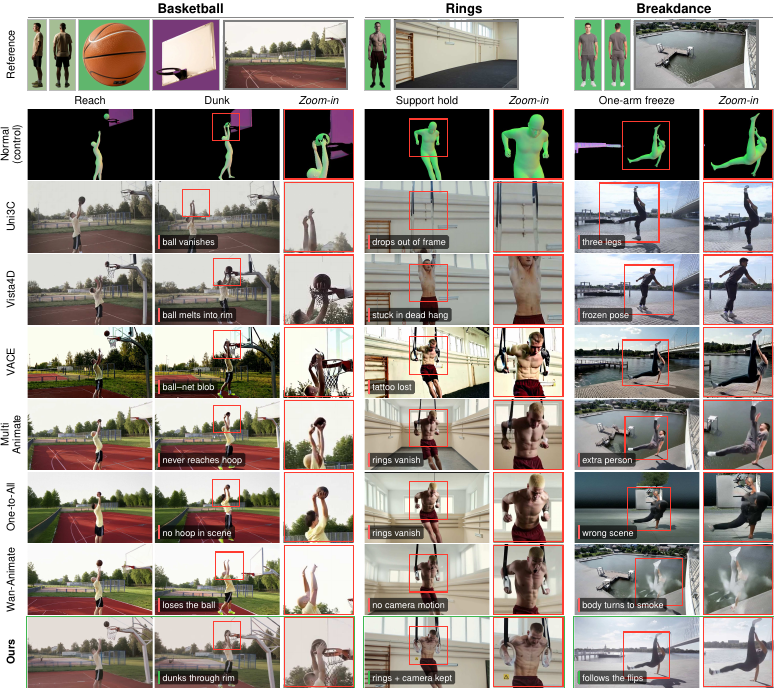}
  \caption{\textbf{Qualitative comparisons.}
  Appearance references and normal controls appear above basketball, rings, and breakdance outputs.
  Matching colors in reference-card backgrounds and normal controls denote the same instance ID.
  \methodname follows challenging poses and interactions while retaining reference details, whereas several baselines exhibit extra limbs, incorrect interactions, and foreground--background inconsistencies.
  Red boxes mark zoom-ins.
  \href{https://jiayi-wu-leo.github.io/omnistage/}{\textcolor{blue}{\textbf{More examples and full videos on the project page.}}}}
  \label{fig:qualitative}
\end{figure*}

%% file: src/experiments/object_control.tex
\subsection{Object Control}
\label{sec:object_control}

\paragraph{Protocol.}
We compare \methodname with object-control baselines~\cite{flashmotion2026,symphomotion2026,versecrafter2026,diffusionasshader2025,trajmaster2025} on HUMOTO, using one randomly extracted, approximately 5\,s clip from each of 735 sequences.
ObjMC, mask mIoU, and track rate are computed over the same 2,175 object instances across methods.
ObjMC measures mean CoTracker3~\cite{cotracker3} point-trajectory error against target trajectories in pixels.
Over target-visible frames, mask mIoU averages mask overlap with missing masks scored as zero, while track rate measures the fraction with nonempty matched masks.

\paragraph{Results.}
As shown in \cref{tab:humoto}, \methodname provides more reliable object control while maintaining high visual quality.
It outperforms the compared state-of-the-art baselines in trajectory following, mask agreement, and tracking coverage, and achieves the highest VBench Quality score.

\input{figures/table_humoto}

%% file: figures/table_humoto.tex
\begin{table}[!htbp]
  \centering
  \captionsetup{skip=6pt}
  \caption{\textbf{Object-trajectory control and visual quality on \mbox{HUMOTO}.}
  One approximately 5\,s clip is randomly extracted from each of 735 sequences.
  Object metrics use 2,175 object instances common to all methods.
  ObjMC is in pixels at $1280\times720$; both quality scores are scaled by 100.
  Green shades mark the top three results per column (darkest first), ranked before rounding.}
  \label{tab:humoto}
  \small
  \setlength{\tabcolsep}{2pt}
  \renewcommand{\arraystretch}{1.25}
  \begin{tabular*}{\columnwidth}{@{\extracolsep{\fill}}lccccc}
    \toprule
    & \multicolumn{3}{c}{Object trajectory} & \multicolumn{2}{c}{Visual quality} \\
    \cmidrule(lr){2-4}\cmidrule(lr){5-6}
    Method & \shortstack{ObjMC\\(px) $\downarrow$}
    & \shortstack{mIoU\\$\uparrow$}
    & \shortstack{Track\\rate $\uparrow$}
    & \shortstack{VBench\\Quality $\uparrow$}
    & \shortstack{VBench-2.0\\Human $\uparrow$} \\
    \midrule
    FlashMotion & \cellcolor{rankthird} 60.6 & 0.131 & 0.596 & 82.33 & 74.95 \\
    SymphoMotion & 66.1 & 0.155 & \cellcolor{rankthird} 0.607 & \cellcolor{ranksecond} 82.60 & \cellcolor{ranksecond} 84.86 \\
    VerseCrafter & 65.0 & \cellcolor{rankthird} 0.159 & \cellcolor{ranksecond} 0.633 & 82.46 & \cellcolor{rankthird} 83.37 \\
    DaS & \cellcolor{ranksecond} 43.6 & \cellcolor{ranksecond} 0.217 & 0.572 & 82.39 & 80.91 \\
    3DTrajMaster & 86.0 & 0.026 & 0.248 & \cellcolor{rankthird} 82.60 & 81.45 \\
    \midrule
    \textbf{Ours} & \cellcolor{rankfirst} \textbf{18.9} & \cellcolor{rankfirst} \textbf{0.529} & \cellcolor{rankfirst} \textbf{0.723} & \cellcolor{rankfirst} \textbf{83.25} & \cellcolor{rankfirst} \textbf{85.81} \\
    \bottomrule
  \end{tabular*}
\end{table}

%% file: src/experiments/user_study.tex
\subsection{User Study}
\label{sec:user_study}

We collected complete responses from 18 participants on 30 randomly selected clips.
For each clip, participants viewed anonymized outputs from \methodname and five baselines---Uni3C, Vista4D, SCAIL, MultiAnimate, and VACE---with randomized clip and candidate orders.
They selected the best result for human naturalness (body motion and facial expressions), scene naturalness (scene dynamics, foreground--background harmony, and camera movement), and overall visual quality.
\methodname received 60.2\%, 57.4\%, and 60.9\% of the votes, respectively, with 540 judgments per question.
These preferences support the perceptual quality of our results on the evaluated examples.
\Cref{tab:userstudy} reports the full preference distribution; protocol details are provided in \suppref{sec:supp_eval}{C}.

\input{figures/table_userstudy}

%% file: figures/table_userstudy.tex
\begin{table}[!htbp]
  \centering
  \captionsetup{skip=6pt}
  \caption{\textbf{User preferences on 30 randomly selected clips.}
  Percentage of votes from 18 complete responses, with 540 judgments per question.
  Human and Scene measure naturalness; Quality measures overall visual quality.
  Green shades mark the top three results per column (darkest first).}
  \label{tab:userstudy}
  \small
  \setlength{\tabcolsep}{4pt}
  \renewcommand{\arraystretch}{1.25}
  \begin{tabular*}{\columnwidth}{@{\extracolsep{\fill}}lccc}
    \toprule
    Method & \multicolumn{3}{c}{Votes (\%) $\uparrow$} \\
    \cmidrule(lr){2-4}
    & Human & Scene & Quality \\
    \midrule
    Uni3C & \cellcolor{ranksecond} 14.3 & \cellcolor{ranksecond} 16.5 & \cellcolor{ranksecond} 14.4 \\
    Vista4D & 8.5 & \cellcolor{rankthird} 9.1 & 8.5 \\
    SCAIL & \cellcolor{rankthird} 9.3 & 8.9 & \cellcolor{rankthird} 9.1 \\
    MultiAnimate & 2.6 & 2.6 & 2.4 \\
    VACE & 5.2 & 5.6 & 4.6 \\
    \midrule
    \textbf{Ours} & \cellcolor{rankfirst} \textbf{60.2} & \cellcolor{rankfirst} \textbf{57.4} & \cellcolor{rankfirst} \textbf{60.9} \\
    \bottomrule
  \end{tabular*}
\end{table}

%% file: src/experiments/ablations.tex
\subsection{Ablation}
\label{sec:ablations}

\input{figures/table_ablations}

\Cref{tab:ablations} shows that removing spatial control perturbations during training weakens camera and pose control and lowers VBench Quality.
This is consistent with perturbations helping the model accommodate mismatches between coarse geometric controls and video silhouettes.
Removing the dedicated background slot while retaining background references and treating them like foreground references similarly degrades these measures.
This supports distinct conditioning for instance-directed foreground appearance routing and global background adaptation.

%% file: figures/table_ablations.tex
\begin{table}[!htbp]
  \centering
  \captionsetup{skip=6pt}
  \footnotesize
  \setlength{\tabcolsep}{2pt}
  \renewcommand{\arraystretch}{1.15}
  \caption{\textbf{Ablation study on \evalsetname\ (500 clips).}}
  \label{tab:ablations}
  \resizebox{\columnwidth}{!}{%
  \begin{tabular}{@{}lcccccccc@{}}
    \toprule
    Variant & \multicolumn{3}{c}{Camera} &
      \multicolumn{3}{c}{Pose} &
      \multicolumn{2}{c}{Visual quality} \\
    \cmidrule(lr){2-4} \cmidrule(lr){5-7} \cmidrule(lr){8-9}
     & \shortstack{RotErr\\($^\circ$) $\downarrow$}
     & \shortstack{TransErr\\(m) $\downarrow$}
     & \shortstack{RPE$_{\mathrm{rot}}$\\($^\circ$) $\downarrow$}
     & \shortstack{PCK@0.05\\$\uparrow$}
     & \shortstack{PA-MPJPE\\(mm) $\downarrow$}
     & \shortstack{Det.\\$\uparrow$}
     & \shortstack{VBench\\Quality $\uparrow$}
     & \shortstack{VBench-2.0\\Human $\uparrow$} \\
    \midrule
    \shortstack[l]{w/o\\Perturbation} &
      2.04 & 0.187 & 0.115 & 0.860 & 39.5 & 0.975 &
      82.61 & \textbf{93.63} \\
    \shortstack[l]{w/o Dedicated\\BG Slot} &
      1.71 & 0.180 & 0.107 & 0.860 & 39.3 & 0.977 & 82.69 & 93.50 \\
    \midrule
    \textbf{Ours} & \textbf{1.58} & \textbf{0.175} & \textbf{0.101} &
      \textbf{0.877} & \textbf{35.8} & \textbf{0.979} &
      \textbf{82.79} & 93.26 \\
    \bottomrule
  \end{tabular}%
  }
\end{table}

%% file: src/5_conclusion.tex
\section{Conclusion}
\label{sec:conclusion}

We presented \methodname, a single-stage framework combining controls rendered from editable coarse 3D scenes, unaligned foreground and background appearance references, and text.
Matching instance IDs in references and controls link foreground appearances to designated scene instances, while direct reference conditioning throughout denoising enables synthesis without control-aligned keyframes.
Our scalable, automated pipeline constructs \datasetname from ordinary monocular videos, using masked surface normals to bridge video-derived and rendered controls without ground-truth 3D annotations or synthetic target videos.
This enables flexible video authoring with independently specified scene configurations and appearance references.

\paragraph{Limitations.}
Our coarse scene controls may not capture complex physical interactions such as collisions, deformation, fracture, and fluid dynamics, potentially misleading generation.
Appearance crosstalk can also occur with many references.
Improving physical control and appearance routing with larger reference banks remains future work.

%% file: src/6_references.tex
{
  \small

\input{main.bbl}
}

%% file: src/X_suppl.tex
\clearpage
\appendix
\maketitlesupplementary

This supplement provides implementation details in \suppref{sec:supp_implementation}{A}, training-data construction in \suppref{sec:supp_data}{B}, and evaluation-input construction and protocols in \suppref{sec:supp_eval}{C}.

\begingroup
\color{blue}
\hypersetup{urlcolor=blue}
\section*{Video Results}
The project page at \url{https://jiayi-wu-leo.github.io/omnistage/} presents extensive video results from \methodname and comparisons with baseline methods.
We encourage readers to view the full videos to assess motion, temporal consistency, and visual quality.
\par\endgroup

\input{src/supplementary/implementation}

\input{src/supplementary/data_details}
\input{src/supplementary/evaluation}

%% file: src/supplementary/implementation.tex
\section{Implementation Details}
\label{sec:supp_implementation}

\subsection{Backbone and Optimization}
\label{sec:supp_optimization}

\methodname is initialized from Wan2.2-Fun-A14B-Control, whose high- and low-noise denoising experts share the same conditioning interface. The frozen variational autoencoder (VAE) encodes videos, masked surface-normal controls, ID-code maps, and appearance references into 16-channel latent representations. The video input projection receives 48 channels by concatenating the noisy-video, normal, and video-side ID latents. A separate foreground-reference projection receives 32 channels by concatenating the appearance and reference-side ID latents.

We adapt the transformer using rank-64 low-rank adaptation (LoRA) modules with $\alpha=32$, applied to the query, key, value, and feed-forward projections, together with trainable conditioning parameters. The VAE and text encoder remain frozen, as do the base model weights outside the trained conditioning parameters and low-rank updates. The pretrained projection weights associated with the noisy-video input channels are kept fixed.

AdamW uses separate parameter groups for LoRA and conditioning parameters, with base learning rates of $10^{-4}$ and $10^{-5}$ and weight decay of 0.03 and 0, respectively. Its momentum coefficients are $(0.9,0.999)$ and its numerical-stability constant is $10^{-10}$. We use a cosine learning-rate schedule with 50 warmup steps and clip the gradient norm to 0.05.

The high- and low-noise experts are trained separately in BF16, each on eight NVIDIA H200 GPUs for approximately 15 days. A per-GPU batch size of 1 and gradient accumulation of 1 yield an effective batch size of 8 per expert. We use the checkpoint saved at training step 12,000 for evaluation. \Cref{tab:training} summarizes the training settings.

Appearance routing and video synthesis are learned jointly under the flow-matching objective in \cref{eq:loss}, using the original videos as supervision. For target latent $z_0=E(X)$ and Gaussian noise $\epsilon$, the training input is $z_\sigma=(1-\sigma)z_0+\sigma\epsilon$, and the velocity target is $\epsilon-z_0$. We use a timestep shift of 5 and sample schedule indices uniformly within each expert's assigned noise range. During training, normal controls (the geometry condition), appearance references, and ID conditions are independently dropped with probability 0.1 each. Text conditioning is dropped with probability 0.5. Appearance routing is learned through the same video-generation objective without a separate routing loss.

\input{figures/table_training}

\subsection{Reference Canvas and ID Encoding}
\label{sec:supp_canvas}

For each foreground instance, the loader samples reference views from its available reference bank. A canvas contains at most 12 reference tiles, and several tiles may describe the same instance. Human references receive priority, with a preferred body view retained when available and complementary face views included when the canvas budget permits. Other visible instances are prioritized according to projected size.

Reference rectangles preserve their aspect ratios and are packed using a MaxRects procedure. Projected instance sizes guide allocation with exponent 0.6. The relative size floor is 0.35, the face/body floor is 0.5, and scale jitter is sampled log-uniformly from $[0.85,1.18]$. The target rectangle coverage is 0.75. When an allocation cannot be packed, fallback policies relax size proportionality. Random mirroring further varies the layout. Projected size controls canvas allocation while leaving reference poses, pixel locations, and timestamps unregistered to the target video.

Reference selection and layout vary across repeated visits to a clip, while its instance-ID encoding $\pi$ remains fixed, seeded by the sample index. Positive integers identify foreground instances, and zero denotes background or unassigned regions in the discrete ID maps. Each ID is encoded as a distinct three-channel RGB vector, with the palette expanded when needed.

For reference $r_j$ assigned to instance $a_j$, its foreground mask defines an ID-code map $M_j$: pixels inside the mask receive $\pi(a_j)$, and other pixels receive the no-foreground-ID encoding. The same encoding supplies video-side codes for instances selected onto the reference canvas:

\begin{equation}
C^V=\phi_\pi(I).
  \label{eq:id_codes}
\end{equation}

Here $\phi_\pi$ assigns the corresponding code to selected instance pixels and the no-foreground-ID encoding elsewhere. Reference selection does not remove the normal controls of unselected instances. Appearance references and their ID-code maps are packed with a shared layout:

\begin{equation}
(A,C^R)=\operatorname{Pack}_{\omega}
\left(\{(r_j,M_j)\}_{j=1}^{J}\right),
  \label{eq:pack}
\end{equation}

where $\omega$ controls selection and layout. Unused regions contain neutral appearance and no foreground ID. The VAE encodes the appearance and ID-code canvases separately before their latents are concatenated.

\subsection{ID-Guided Appearance Routing}
\label{sec:supp_attention}

Matching ID codes accompany each foreground reference and its designated instance in the geometric controls. After projection, these codes provide a shared instance cue within foreground-reference and video tokens, even when the reference layout, pose, and viewpoint differ from the controlled scene.

The transformer processes foreground-reference, video, and background tokens through joint attention (\cref{fig:method}). Flow-matching supervision teaches it to use the ID cues to associate each appearance reference with its designated instance in the geometric controls, while integrating global background context. The resulting routing is learned jointly with video synthesis and transfers appearance under the specified layout and motion.

\subsection{Perturbing Geometric Controls}
\label{sec:supp_perturbation}

We perturb non-person geometric controls in image space to accommodate silhouette differences between video-derived controls and coarse 3D assets. Eligible instances are identified from the instance metadata and ID maps. Each instance independently receives a translation of up to 3\% of the image dimensions, a rotation within $\pm3^\circ$, and horizontal and vertical scales sampled independently from $[0.95,1.05]$. An additional boundary displacement is enabled with probability 0.5, using a band of 3, 5, or 7 pixels and shifts of up to 4 pixels.

The sampled parameters are held fixed throughout the clip. Each instance's normal and ID maps undergo the same spatial transform, using bilinear interpolation for normals and nearest-neighbor interpolation for discrete IDs. The original video remains the training target. These augmentations operate directly on the control images, and human controls do not receive these spatial perturbations.

\subsection{Background Encoding and Inference}
\label{sec:supp_background}

The current data manifests provide one to three background references per sample. Background images are resized to half the foreground canvas dimensions and encoded independently by the VAE. Their latents are projected into tokens, augmented with a learned background role embedding, and appended after the video tokens. Independent encoding keeps separate background views from being mixed by the VAE's temporal processing.

Foreground appearance and ID latents occupy temporal rotary position 0. Video, normal, and video-side ID latents share positions $1,\ldots,T_z$, where $T_z$ is the latent video length. Background references occupy distinct temporal positions $-1,-11,-21$, retaining local spatial coordinates within each image grid. The dedicated background slot denotes this separate background context and its role and positional encoding. \Cref{fig:rope} illustrates this arrangement.

At inference, creators arrange and animate coarse 3D human and object assets, specify a camera trajectory, and supply foreground appearance references, reference-to-instance assignments, background references, and text. Rendering resolves visibility through depth ordering and produces masked normal and instance-ID sequences in the training view-space convention. Foreground masks and assignments determine the appearance and ID canvases.

Starting from Gaussian video noise, \methodname synthesizes the video with the geometric, appearance, ID, and text conditions retained throughout denoising. We use the Flow-Matching Euler sampler with 25 denoising steps, a classifier-free guidance (CFG) scale of 4.5, a timestep shift of 5, and random seed 42 (\cref{tab:inference}). On the scheduler's 1,000-step scale, the high-noise expert handles $t\geq900$ and the low-noise expert handles $t<900$. Only the resulting video latents are decoded into output frames. The model generates 81-frame videos at $720\times1280$ resolution and 16 fps, without requiring a target-view anchor image or a control-aligned intermediate keyframe.

\input{figures/table_inference}

%% file: figures/table_training.tex
\begin{table}[t]
  \centering
  \small
  \setlength{\tabcolsep}{3pt}
  \begin{tabular}{@{}>{\raggedright\arraybackslash}p{0.49\columnwidth}>{\raggedright\arraybackslash}p{0.47\columnwidth}@{}}
    \toprule
    Setting & Value \\
    \midrule
    Backbone & Wan2.2-Fun-A14B-Control \\
    Resolution & $720\times1280$ \\
    Frames / preprocessing rate & 81 / 16 fps \\
    LoRA rank / alpha & 64 / 32 \\
    LoRA learning rate & $10^{-4}$ \\
    Conditioning learning rate & $10^{-5}$ \\
    Optimizer & AdamW \\
    AdamW betas / epsilon & $(0.9,0.999)$ / $10^{-10}$ \\
    LoRA / conditioning weight decay & 0.03 / 0 \\
    Learning-rate schedule & Cosine, 50 warmup steps \\
    Maximum gradient norm & 0.05 \\
    Precision & BF16 \\
    Batch per GPU / accumulation & 1 / 1 \\
    Effective batch per expert & 8 \\
    Training timestep shift & 5 \\
    Noise-level sampling & Uniform schedule indices within each expert's range \\
    Normal / appearance / ID dropout & 0.1 each, independently \\
    Text dropout & 0.5 \\
    GPUs per expert & $8\times$ NVIDIA H200 \\
    Training time per expert & Approximately 15 days \\
    Evaluated checkpoint step & 12,000 \\
    \bottomrule
  \end{tabular}
  \caption{\textbf{Training settings.}
  Shared settings for the separately trained high- and low-noise experts.}
  \label{tab:training}
\end{table}

%% file: figures/table_inference.tex
\begin{table}[t]
  \centering
  \small
  \setlength{\tabcolsep}{3pt}
  \begin{tabular}{@{}>{\raggedright\arraybackslash}p{0.39\columnwidth}>{\raggedright\arraybackslash}p{0.57\columnwidth}@{}}
    \toprule
    Setting & Value \\
    \midrule
    Sampler & Flow-Matching Euler \\
    Denoising steps & 25 \\
    CFG scale & 4.5 \\
    Timestep shift & 5 \\
    Expert switching & High for $t\geq900$, low for $t<900$, on a 1,000-step scale \\
    Random seed & 42 \\
    \bottomrule
  \end{tabular}
  \caption{\textbf{Inference settings.}
  Conditions remain available throughout denoising.}
  \label{tab:inference}
\end{table}

%% file: src/supplementary/data_details.tex
\section{Training Data Construction}
\label{sec:supp_data}

\Cref{fig:data_pipeline} summarizes the automated construction of \datasetname training data.
For each retained video, specialized pretrained models construct geometric controls, foreground and background appearance references, and text.
The original video remains the training target throughout this process.

\subsection{Source Video Filtering and Rebalancing}
\label{sec:supp_filtering}

We construct \datasetname from ordinary video clips in HumanVid~\cite{humanvid2024} and OpenVidHD~\cite{openvid2024}.
Before condition construction, we filter out clips with subtitles, black borders, hard cuts, or gradual scene transitions.
We also exclude clips with foreground occupancy above 50\% of the image area or insufficient background clarity.
This screening reduces visual interference and scene discontinuities and retains background evidence for appearance-reference construction.

For rebalancing, we use ViPE estimates to measure the maximum angle $R$ between camera optical axes across frames and the normalized translation span $P$.
The latter is the maximum distance between camera centers divided by the median scene depth, computed as the median of per-frame medians over positive depth values.
We round $R$ and $P$ to two and four decimal places, respectively, before classification.
Clips are classified as static when $R<3^\circ$ and $P<0.03$, heavy when $R\geq12^\circ$ and $P\geq0.15$, and moderate otherwise.

SAM3.1 segments people to determine the person count for each clip.
We form three groups: one person, two people, and three or more people.
The retained clips are rebalanced based on camera-motion level and person-count group to improve diversity and balance across these two dimensions.
The selected clips provide the original RGB training targets.

\subsection{Condition Construction}
\label{sec:supp_perception}

\paragraph{Geometric controls.}
Claude Opus 4.6 identifies candidate foreground instances, and SAM3.1~\cite{sam32025} segments and tracks them across the video.
Each track receives a persistent instance ID within the clip.
For people, SAM~3D Body~\cite{sam3dbody2026} predicts meshes from which we render surface normals.
For other foreground objects, NormalCrafter~\cite{normalcrafter2025} estimates temporally consistent normals.
The tracked masks combine these outputs with consistent visibility ordering into a masked surface-normal sequence $N$ and a corresponding discrete instance-ID sequence $I$, aligned with the original video $X$.
Background and unassigned regions in $I$ receive ID zero.

NormalCrafter estimates normals at its internal processing resolution, after which the outputs are resized and synchronized with the source clip.
Normal controls record visible surface orientations in view space, with unit-normal components mapped to image values by $(n+1)/2$.
The assembled controls preserve the spatial arrangement, silhouettes, and temporal changes observed in the video without requiring ground-truth 3D annotations.

Video-derived controls follow observed silhouettes, whereas controls rendered from coarse 3D assets may have approximate silhouettes.
During training, we therefore sample spatial perturbations independently for non-person instances and apply each instance's transform consistently across frames to both its normal and ID maps.
Only the conditioning inputs are perturbed, and the original video remains unchanged.
Appendix~\ref{sec:supp_implementation} provides the perturbation settings.

\paragraph{Foreground appearance references.}
\label{sec:supp_references}
Tracked foreground regions provide candidate crops for instance-specific reference banks.
For people, body views and face close-ups offer complementary appearance evidence.
After reference screening, FLUX.2 augments the selected images by varying pose, viewpoint, illumination, or surrounding context while aiming to preserve subject identity.
When generating multiple references for the same instance, we proceed recursively, conditioning subsequent generations on previously generated references to maintain consistent identity and appearance across the set.
SAM3 extracts foreground masks from the augmented images, and each reference retains its assignment to the tracked instance from which it was derived.

The resulting images serve as appearance conditions rather than replacement video targets.
Their variation discourages copy-and-paste shortcuts and simulates the misalignment between references and geometric controls encountered during authoring.
Reference selection, ID encoding, and canvas packing are described in Appendix~\ref{sec:supp_implementation}.

\paragraph{Background appearance references.}
We select one to three keyframes according to the magnitude of camera motion.
HunyuanImage-3.0-Instruct removes foreground content from the selected frames, producing background images that FLUX.2 then augments with viewpoint changes.
Multiple background references are generated recursively, using previously generated references to condition subsequent views and maintain consistent scene content and appearance.
These references describe the scene's global appearance without requiring dense spatial correspondence with the target video.
Background references are selected and encoded separately from the foreground reference canvas, as detailed in Appendix~\ref{sec:supp_implementation}.

\paragraph{Text descriptions.}
Claude Opus 4.6 generates structured descriptions covering foreground subjects, background, camera movement, foreground--background harmonization, scene dynamics, and film style.
The text budget is 640 tokens.
When shortening is necessary, film-style and harmonization content are removed before the more direct descriptions of subjects and scene behavior.
Text complements the visual conditions, while instance IDs specify the reference-to-instance associations.

\subsection{Validation and Quality Control}
\label{sec:supp_validation}

Reference screening considers recognizability, visibility, truncation, and complementary views, with Claude Opus 4.6 supporting the selection process.
Low-quality or heavily occluded crops are excluded before reference augmentation.
Foreground masks remove irrelevant crop surroundings before the selected references are packed onto the canvas.

Before training, we reject invalid condition bundles containing empty masks, unreadable assets, or missing required components.
The loader samples a common temporal window for the video and geometric controls and coordinates their spatial resizing.
Discrete instance-ID maps use nearest-neighbor resampling to preserve their labels.
These operations synchronize temporal sampling and spatial resizing across the video and control streams, while appearance references retain their separate selection and layout.

Intermediate quality reports record processing status and support resuming individual stages when a bundle is incomplete.
The retained training examples pair the original videos with the constructed conditions, without requiring synthetic target videos.

\subsection{Training Set Statistics}
\label{sec:supp_manifest}

\input{figures/table_data}

The \datasetname training set contains 35,407 clips from HumanVid and OpenVidHD.
\Cref{tab:data} summarizes its source composition.
Each entry is identified by a unique dataset/clip key.
The evaluation set and its separation from the training set are described in Appendix~\ref{sec:supp_eval}.

%% file: figures/table_data.tex
\begin{table}[t]
  \centering
  \small
  \begin{tabular}{lr}
    \toprule
    Source & Training clips \\
    \midrule
    HumanVid & 6,874 \\
    OpenVidHD & 28,533 \\
    \midrule
    Total & 35,407 \\
    \bottomrule
  \end{tabular}
  \caption{\textbf{Source composition of the \datasetname training set.}
  Counts represent unique dataset/clip keys.}
  \label{tab:data}
\end{table}

%% file: src/supplementary/evaluation.tex
\section{Evaluation Inputs and Protocols}
\label{sec:supp_eval}

This section describes evaluation input construction and the reported camera, human-motion, object-control, video-quality, user-study, and ablation measurements.

\subsection{OmniVid-Eval Construction}
\label{sec:supp_omnivid_eval}

\input{figures/table_eval_data}

The complete \evalsetname test set contains 500 clips: 200 single-person and 300 multi-person clips.
Within each subset, static, moderate, and heavy camera-motion clips each account for approximately one third, following the motion-level definitions in Appendix~\ref{sec:supp_data}.
The test set comprises 162 HumanVid and 338 OpenVidHD clips (\cref{tab:eval_data}).
Each entry is identified by a dataset/clip key, and the training and evaluation manifests have no keys in common.
All 500 clips are used for evaluation.

It supplies video-derived masked normal sequences and tracked instance-ID maps for reconstruction-style tests.
The common construction procedures for geometric controls, foreground and background appearance references, and text are described in Appendix~\ref{sec:supp_data}.
Evaluation settings and method-specific task subsets are described below.

\subsection{HUMOTO Evaluation Input Construction}
\label{sec:supp_humoto_inputs}

HUMOTO provides animated 3D meshes of people interacting with objects, allowing geometric controls to be rendered under sampled camera trajectories.
We construct evaluation inputs from these animations by rendering instance-specific controls and generating appearance references for the human subjects, objects, and background.

The separate HUMOTO evaluation uses 735 clips, each randomly extracted as an approximately 5\,s segment from a different source sequence.

\paragraph{Camera sampling and geometric controls.}
We sample reproducible camera trajectories around the interaction scene using two or three evenly spaced camera keyframes.
The scene center and radius $r$ are obtained from the union of mesh bounding boxes at seven uniformly sampled poses within the clip, with $r$ equal to half the bounding-box diagonal.
Camera positions and vertical fields of view (FoV) are interpolated with natural cubic splines, while orientations use smoothstep-eased quaternion interpolation.
The sampling parameters are listed in \cref{tab:humoto_camera_sampling}.

\input{figures/table_humoto_camera_sampling}

Each human and object receives a unique instance ID that remains consistent across the animation and its appearance references.
Rendering resolves visibility and produces view-space masked surface-normal and instance-ID sequences with 81 frames at $720\times1280$ and 16 fps.

\paragraph{Foreground appearance references.}
For each object instance, we isolate its mesh and render an untextured clay image from a canonical viewpoint in the object's local coordinate frame.
Claude Opus 4.6 samples a diverse appearance description based on the object category, and FLUX combines this description with the clay render to generate a photorealistic reference.
For human instances, Claude Opus 4.6 samples diverse appearance prompts, and FLUX directly generates full-body references or facial close-ups.

When multiple references are required for the same instance, we generate them recursively, conditioning subsequent generations on previously generated references while varying the viewpoint or framing.
This maintains consistent identity and appearance across the reference set.
SAM3.1 extracts foreground masks from the generated images, and each reference is associated with the same instance ID as its designated mesh.

\paragraph{Background references and text.}
Background references are generated from scene descriptions appropriate to the interaction, depicting photorealistic environments without the foreground subjects or manipulated objects.
When multiple background views are used, they are generated recursively from previously generated references to maintain consistent scene content and appearance.
These images provide global appearance context independently of the foreground reference canvas.

Claude Opus 4.6 combines the activity description, rendered normal frames, and generated foreground and background references to produce a video caption describing appearance, interaction, scene context, and camera movement.
The evaluation metrics are defined below.

\subsection{Comparison Settings}
\label{sec:supp_eval_setup}

We evaluate each baseline through its supported conditioning interface.
\Cref{tab:comparison_settings} lists the control inputs, appearance sources, and native output settings.
VACE uses normal controls and foreground/background references for full-frame generation.
One-to-All and Wan-Animate are evaluated only on the 200 single-person clips because they do not support multi-person control.

\input{figures/table_comparison_settings}

\paragraph{Camera-control inputs.}
Source-video appearance is used primarily by camera-control baselines whose geometric and appearance conditions are coupled.
Retaining it preserves the alignment expected by their interfaces.
Since this comparison measures camera-trajectory accuracy, this setting supports a fair comparison and provides favorable appearance alignment for some baselines.
Despite using unaligned references, \methodname remains competitive with state-of-the-art methods and achieves the lowest translation and relative rotation errors among the compared methods (\cref{tab:main}).

\paragraph{Reference-keyframe preparation.}
For methods requiring an aligned first frame, FLUX.2 synthesizes one from the first-frame normal control and foreground/background appearance references.
The resulting image is shared across those methods for each clip.

\paragraph{Temporal and spatial alignment.}
Evaluation uses method-specific correspondences to target times, aligning estimated camera trajectories to a common timeline.
HUMOTO object metrics use the $720\times1280$, 81-frame target grid.
Spatial measurements account for each method's resizing, padding, or cropping.

\subsection{Evaluation Metrics}
\label{sec:supp_geometry_metrics}
\label{sec:supp_object_quality_metrics}

\paragraph{Camera control.}
We report rotation error (RotErr), translation error (TransErr), and rotational relative pose error (RPE$_{\mathrm{rot}}$) only for methods accepting camera control.
We compare ViPE-estimated source and generated camera trajectories relative to their first frame after least-squares translation-scale alignment.
RotErr and RPE$_{\mathrm{rot}}$ are measured in degrees, and TransErr is measured in meters.
RPE$_{\mathrm{rot}}$ uses consecutive evaluated frames.

\paragraph{Human-motion control.}
We use SAM~3D Body to estimate 2D and 3D human keypoints in the source and generated videos.
Pose metrics comprise PCK@0.05, Procrustes-aligned mean per-joint position error (PA-MPJPE) in millimeters, and detection rate.
PCK@0.05 thresholds keypoint error at 5\% of the image-clipped target-keypoint box's longer side.
PCK and PA-MPJPE average over matched person-frames.
Detection rate divides matched by target person-frames.
Per-clip metrics are averaged over available values within each reported split.

\paragraph{HUMOTO object metrics.}
The three object metrics in \cref{tab:humoto} are computed per object and averaged over the same set of 2,175 non-person object instances for every method.
ObjMC is the mean Euclidean distance between point trajectories predicted by CoTracker3~\cite{cotracker3} and ground-truth trajectories, measured in pixels at $1280\times720$ without alignment.
It uses ground-truth-visible point--frame pairs and excludes the initialization frame.
For mask evaluation, we match each target object to the SAM3 track with the highest first-frame mask intersection over union (IoU) above 0.05, restricting candidates to the same object label when available.
We compute mean intersection over union (mIoU) between predicted and ground-truth masks over frames where the ground-truth object is visible, assigning zero to missing or empty predictions.
Track rate is the fraction of these frames with a nonempty matched mask.

\paragraph{Visual quality and aggregation.}
The VBench Quality Score combines seven prompt-free quality dimensions using the benchmark's normalization and weights.
The VBench-2.0 Human Fidelity score averages the Human Anatomy, Identity, and Clothes category scores.
Each dimension is averaged over samples with valid scores.
Both quality scores are multiplied by 100.
One-to-All and Wan-Animate quality scores use only the 200 single-person clips and are excluded from the 500-clip quality ranking.
HUMOTO visual-quality scores use the same aggregate definitions.
Rank highlights in the main comparison tables use unrounded means, so values that coincide at the displayed precision may have different ranks.

\subsection{User Study}
\label{sec:supp_user_study}

The study uses 30 randomly selected clips covering single-person and multi-person scenes.
Eighteen participants completed all 30 clips and three questions, yielding 540 judgments per question and 1,620 choices in total.
Each trial displays videos from \methodname, Uni3C, Vista4D, SCAIL, MultiAnimate, and VACE side by side with synchronized playback.
Method names are hidden.
Clip order and the candidate order within each clip are randomized for each participant.
Participants choose the most natural people (body motion and facial expressions), the most natural scene (scene dynamics, foreground--background harmony, and camera movement), and the best overall visual quality.
\Cref{tab:userstudy} gives the complete preference distribution.

\subsection{Ablation Settings}
\label{sec:supp_ablations}

\Cref{tab:ablations} reports the ablation results on all 500 \evalsetname clips.
All variants use the same training data, number of training steps, and inference settings as the full model, differing only in the ablated components.
The variant without perturbation disables spatial perturbations of geometric controls during training.
The variant without a dedicated background slot retains the background appearance references but assigns their tokens temporal rotary position 0, matching the foreground references, instead of separate negative temporal positions.
It also reuses the foreground-reference projection for background references, removing the separate background projection.

%% file: figures/table_eval_data.tex
\begin{table}[t]
  \centering
  \small
  \begin{tabular}{lr}
    \toprule
    Source & Evaluation clips \\
    \midrule
    HumanVid & 162 \\
    OpenVidHD & 338 \\
    \midrule
    Total & 500 \\
    \bottomrule
  \end{tabular}
  \caption{\textbf{\evalsetname source composition.}
  Counts represent unique dataset/clip keys, with no shared keys between the training and evaluation splits.
  The evaluation set includes 200 single-person and 300 multi-person clips.}
  \label{tab:eval_data}
\end{table}

%% file: figures/table_humoto_camera_sampling.tex
\begin{table}[t]
  \centering
  \small
  \setlength{\tabcolsep}{4pt}
  \renewcommand{\arraystretch}{1.12}
  \begin{tabular}{@{}>{\raggedright\arraybackslash}p{0.29\linewidth}>{\raggedright\arraybackslash}p{0.67\linewidth}@{}}
    \toprule
    Parameter & Sampling rule \\
    \midrule
    Camera keyframes & 2 or 3 \\
    Initial azimuth & Uniform over $[0^\circ,360^\circ)$ \\
    Azimuth sweep & Magnitude uniform over $[20^\circ,60^\circ]$, with random direction \\
    Initial elevation & Uniform over $[10^\circ,30^\circ]$ \\
    Elevation drift & Uniform over $[-8^\circ,8^\circ]$ \\
    Vertical field of view & Base uniform over $[38^\circ,50^\circ]$, plus per-keyframe jitter uniform over $[-2^\circ,2^\circ]$ \\
    Camera distance & $d_j=\frac{r}{\tan(\mathrm{FoV}_j/2)}m(1+\epsilon_j)$,\newline
      $m\sim U(0.85,1.0)$,\newline
      $\epsilon_j\sim U(-0.06,0.06)$ \\
    Look-at offset from scene center & Each horizontal axis: $U(-0.08r,0.08r)$.\newline
      Vertical axis: $U(-0.04r,0.04r)$ \\
    Random seed & Determined by the sample identifier and clip index \\
    \bottomrule
  \end{tabular}
  \caption{\textbf{HUMOTO camera-trajectory sampling.}
  The radius $r$ is half the diagonal of the scene bounding box.
  Camera positions and vertical fields of view use natural cubic splines, and orientations use smoothstep-eased quaternion interpolation.}
  \label{tab:humoto_camera_sampling}
\end{table}

%% file: figures/table_comparison_settings.tex
\begin{table*}[t]
  \centering
  \footnotesize
  \setlength{\tabcolsep}{2.8pt}
  \renewcommand{\arraystretch}{1.15}
  \begin{tabular*}{\textwidth}{@{\extracolsep{\fill}}>{\raggedright\arraybackslash}p{0.145\textwidth}>{\raggedright\arraybackslash}p{0.33\textwidth}>{\raggedright\arraybackslash}p{0.275\textwidth}cr@{}}
    \toprule
    Method & Control inputs & Appearance source & $H\times W$ & Frames \\
    \midrule
    \multicolumn{5}{l}{\textbf{\evalsetname: camera and human-motion control}} \\
    \midrule
    Uni3C & Camera trajectory and human pose & Source first frame & $576\times1024$ & 81 \\
    ReCamMaster & Camera trajectory & Source video & $480\times832$ & 81 \\
    Vista4D & Camera trajectory and point-cloud warps & Source first frame & $384\times672$ & 81 \\
    WorldForge & Point-cloud warps & Source first frame & $464\times832$ & 81 \\
    TrajectoryCrafter & Point-cloud warps and masks & Source first frame & $384\times672$ & 49 \\
    VACE & Masked normals & Foreground/background references & $720\times1280$ & 81 \\
    SCAIL & 3D skeleton sequence & Synthesized first frame & $512\times896$ & 81 \\
    MultiAnimate & 2D poses and person masks & Synthesized first frame & $480\times832$ & 81 \\
    One-to-All & Human pose sequence & Synthesized first frame & $576\times1024$ & 81 \\
    Wan-Animate & Human pose sequence & Synthesized first frame & $720\times1280$ & 81 \\
    \midrule
    \multicolumn{5}{l}{\textbf{HUMOTO: object control}} \\
    \midrule
    FlashMotion & 2D box trajectories & Synthesized first frame & $704\times1280$ & 81 \\
    SymphoMotion & Camera and 3D point trajectories & Synthesized first frame & $480\times832$ & 81 \\
    VerseCrafter & Camera and object trajectories & Synthesized first frame & $720\times1280$ & 81 \\
    DaS & Normals as tracking control & Synthesized first frame & $480\times720$ & 49 \\
    3DTrajMaster & 3D pose trajectories & Text only & $480\times720$ & 49 \\
    \bottomrule
  \end{tabular*}
  \caption{\textbf{Baseline inputs and native output settings.}
  Image sizes are in pixels before evaluation preprocessing.
  Point-cloud warps are constructed from the source video using AllTracker, with the first frame as the anchor.}
  \label{tab:comparison_settings}
\end{table*}